\PassOptionsToPackage{numbers,sort&compress}{natbib}
\documentclass[11pt]{cambrian}
\usepackage{placeins}
\usepackage{float}

\definecolor{jdred}{RGB}{225,37,27}
\definecolor{jdpink}{RGB}{255,107,138}
\definecolor{jdrose}{RGB}{255,236,240}
\colorlet{oursrow}{jdrose}
\hypersetup{colorlinks=true,citecolor=jdred,linkcolor=black,urlcolor=jdpink!72!black}

\renewcommand{\headrule}{\textcolor{jdred}{\DefaultHeadRule}}
\renewcommand{\footrule}{\textcolor{jdred}{\DefaultFootRule}}
\renewcommand{\titlefont}{\normalfont\bfseries\fontsize{16}{20}\selectfont\color{jdred!72!black}}
\renewcommand{\headingfont}{\bfseries\fontsize{13}{14}\selectfont\color{jdred!72!black}}
\renewcommand{\absfont}{\fontsize{10.5}{12.5}\selectfont}
\renewcommand{\keywordsfont}{\itshape\linespread{1.2}\fontsize{11}{12}\selectfont}

\fancypagestyle{firststyle}{%
  \fancyhf{}%
  \fancyfoot[C]{\footerfont\bfseries\thepage}%
  \renewcommand{\headrule}{\textcolor{jdred}{\DefaultHeadRule}}%
  \renewcommand{\footrule}{\textcolor{jdred}{\DefaultFootRule}}%
}
\renewcommand{\Authfont}{\bfseries\fontsize{11}{14}\selectfont}
\renewcommand{\Affilfont}{\normalfont\fontsize{10}{13}\selectfont}
\makeatletter
\renewcommand\AB@affilsepx{\protect\\\protect\Affilfont}
\renewcommand{\headrule}{\textcolor{jdred}{\DefaultHeadRule}}
\renewcommand{\footrule}{\textcolor{jdred}{\DefaultFootRule}}
\renewcommand{\maketitle}{%
  \begingroup
    \centering
    \setlength{\parskip}{0pt}%
    {\titlefont\@title\par}%
    \vskip8pt
    {\@author\par}%
  \endgroup
  \thispagestyle{firststyle}%
}
\AtBeginDocument{\hypersetup{pdftitle=\@title,pdfkeywords=\@keywords}}
\makeatother

\title{Native Autoregressive Few-step Video Diffusion Model}
\author[1]{Haoyu Wu}
\author[1]{Weiyang Jin}
\author[1]{Sijin Chen}
\author[2]{Jun-hao Zhuang}
\author[2]{Yaowei Li}
\author[2]{Zihan Su}
\author[2]{Songchun Zhang}
\author[2]{Yuming Li}
\author[2]{Zeyue Xue}
\author[1]{Xihui Liu}
\affil[1]{HKU MMlab}
\affil[2]{Joy Future Academy, JD}
\keywords{autoregressive video generation, few-step diffusion, teacher forcing, score distillation}

\makeatletter
\renewcommand{\@author}{%
  {\Authfont
    \mbox{Haoyu Wu\textsuperscript{1}, Weiyang Jin\textsuperscript{1}, Sijin Chen\textsuperscript{1}, Jun-hao Zhuang\textsuperscript{2}, Yaowei Li\textsuperscript{2}, Zihan Su\textsuperscript{2}}\par
    \mbox{Songchun Zhang\textsuperscript{2}, Yuming Li\textsuperscript{2}, Zeyue Xue\textsuperscript{2}, Xihui Liu\textsuperscript{1}}\par}%
  \vspace{3pt}%
  {\Affilfont\textsuperscript{1}HKU MMlab\quad
    \textsuperscript{2}Joy Future Academy, JD\par}%
}
\renewcommand{\abscontent}{%
  \par\noindent\makebox[\linewidth]{\fontsize{15}{16}\selectfont\textbf{Abstract}}\par
  \nobreak\smallskip
  {\absfont\noindent\begingroup\let\par\relax\theabstract\unskip\endgroup
    \hspace{0.5em}\mbox{\fontsize{9.5}{11}\selectfont\raisebox{-1.5pt}{\includegraphics[height=1.05em]{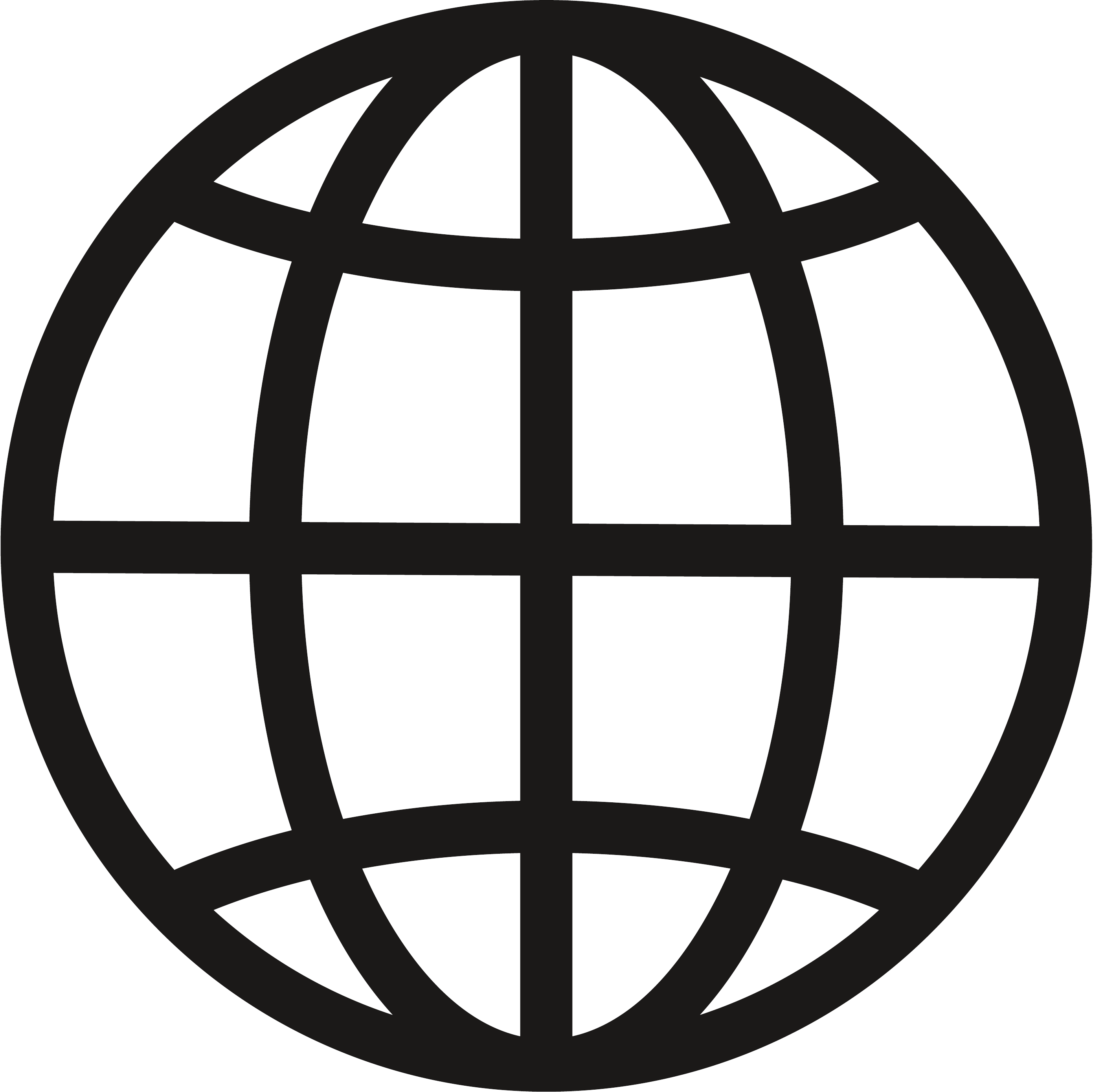}}{}\enspace\textbf{Website:}\enspace
    \href{https://native-ar-video.github.io/}{\texttt{native-ar-video.github.io}}}\par}%
  \vspace{2pt}%
  {\keywordsfont\noindent Keywords: \@keywords\par}%
}
\makeatother
\begin{document}
\begin{abstract}
We study whether we can train a native autoregressive video generation model without bidirectional pretraining. Video is a causal visual representation for temporal evolution, yet the common practice of training autoregressive video generators starts from a bidirectional pretrained model, requiring an additional ODE-init stage to bridge the gap between bidirectional and AR models, yielding suboptimal performance.
Our method introduces (1) multi-step autoregressive video pretraining with an independent KV writer and Decoupled Muon optimizer for faster convergence and better performance; and (2) Causal Score Distillation (CSD) that removes the need for a bidirectional score model in few-step distillation. 
For image-to-video generation on UCF-101, our NAR consistently outperforms the bidirectional model by 21.5\% and bidirectional--teacher-forcing training by 24.2\% in FVD. Evaluated on VBench text-to-video generation, our NAR outperforms Wan2.1-1.3B and MAGI-1-4.5B, and is comparable to Causal Forcing.
To the best of our knowledge, we present the first complete native autoregressive video pipeline from pretraining to few-step distillation, achieving high-quality, few-step video generators.

\end{abstract}

\pagestyle{fancy}
\maketitle
\vspace{0.3em}
\begingroup
\setlength{\intextsep}{5pt}
\begin{figure}[H]
\centering
\captionsetup{font=small,aboveskip=4pt,belowskip=0pt}
\includegraphics[width=0.96\linewidth]{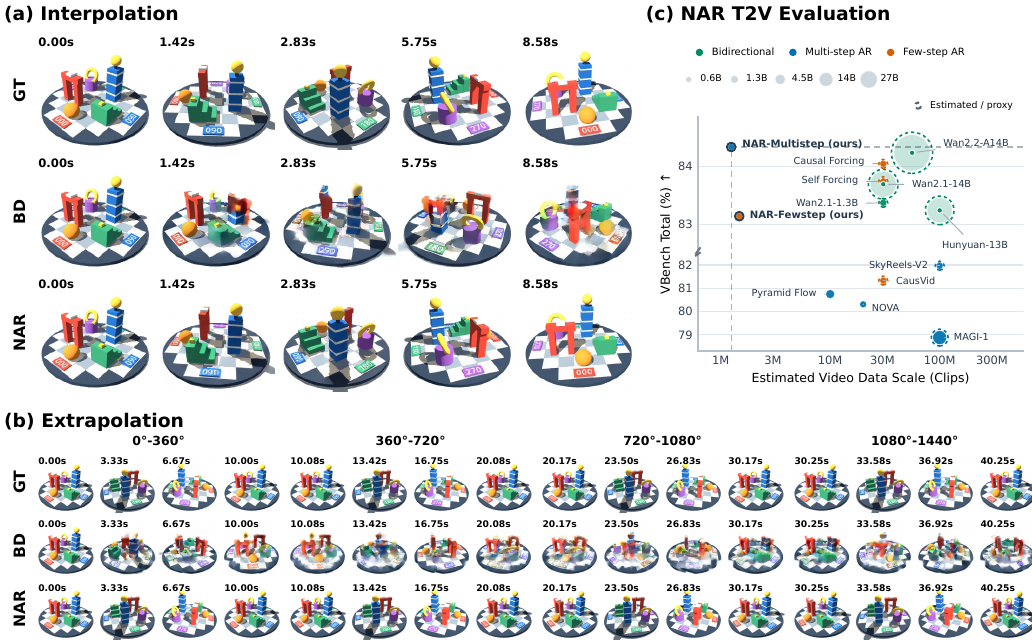}
\caption{\textbf{Autoregressive video modeling analysis and Native Autoregressive (NAR) text-to-video evaluation.}
(a) In unseen start-point interpolation, autoregressive modeling preserves scene structure and camera motion better than the bidirectional model (BD).
(b) In video-length extrapolation over four orbits, autoregressive modeling maintains consistent geometry and motion, whereas the bidirectional model degrades over long rollouts.
(c) On VBench text-to-video generation, our NAR reaches comparable or surpassing performance compared to bidirectional pretrained models and existing autoregressive models with a smaller training video scale and fewer parameters.}
\label{fig:video-scale-vbench}\label{fig:orbit}
\end{figure}

\endgroup \begingroup
\setlength{\parskip}{0pt}
\abscontent
\endgroup
\section{Introduction}
\label{sec:intro}
Video generation is a popular topic in visual generative modeling and has achieved rapid progress~\cite{minimaxh3,hunyuanvideo,wan}. Video data contain temporal evolution: each frame builds on past observations and forms the context for future frames. However, most existing video generation models still start from bidirectional pretraining, where the model jointly denoises all video frames overlooking the causal structure of video data. In this paper, we study whether we can directly train a native autoregressive (NAR) video model without relying on bidirectional pretraining (Fig.~\ref{fig:orbit}).

Recent works have explored building temporally autoregressive video generators along two main lines. One line of work~\cite{nova,pyramidflow,skyreelsv2,magi1,ji2026videoar0} trains multi-step autoregressive diffusion models that iteratively denoise each frame or frame chunk conditioned on past context from scratch. Another line of work~\cite{causvid,selfforcing,causalforcing} builds few-step autoregressive generators by adapting a pretrained bidirectional video model through multiple post-training stages such as teacher forcing, ODE initialization, and distribution matching distillation. Despite their progress, multi-step autoregressive models require many denoising steps per chunk and remain slow at inference, whereas existing few-step methods still require extra adaptation stages to bridge the gap between bidirectional and causal modeling. Concurrent work DirectForcing~\cite{directforcing} shares the motivation of simplifying the training stages for few-step autoregressive generation, yet it still relies on a pretrained bidirectional model; in contrast, our work is unique in pretraining an autoregressive video model, fundamentally addressing the cause of multi-stage adaptation by removing bidirectional pretraining.

To understand the benefit of native autoregressive modeling, we begin with a camera-orbit case study (Fig.~\ref{fig:orbit} and Sec.~\ref{sec:ntf_motivation}) and show that autoregressive training exhibits substantially better interpolation from unseen starting views and extrapolation over longer rollouts than bidirectional training. Because teacher forcing decomposes each video into step-wise transition tasks, the autoregressive model learns reusable temporal transitions rather than memorizing clip-level trajectories. This observation raises a fundamental question: \textbf{can we build an effective and efficient native autoregressive (NAR) video generation model from scratch without bidirectional pretraining?}

In this work, we develop a native autoregressive video generation training strategy that covers both pretraining and few-step distillation. We improve teacher-forcing training by Decoupled Muon and an independent KV-cache writer that resolve gradient conflicts between KV-cache commitment and denoising noisy frames. For few-step distillation, we propose Causal Score Distillation (CSD), which distills the student directly from our pretrained causal teacher on clean context, removing the bidirectional-to-causal gap for strong few-step generation.

We validate our NAR training strategy on both controlled UCF-101~\cite{ucf101} image-to-video benchmarks and large-scale text-to-video generation on VBench~\cite{vbench}. On UCF-101, pure teacher-forcing training from scratch outperforms both bidirectional training and two-stage bidirectional-to-AR adaptation. Decoupled Muon and the independent KV-cache writer bring clear improvements in generation quality, and CSD improves sampling efficiency.
On VBench, our 2B multi-step model achieves the highest Total score of $84.70$, outperforming larger bidirectional and autoregressive baselines including Wan2.1-1.3B~\cite{wan} ($83.37$) and MAGI-1-4.5B~\cite{magi1} ($78.88$), while our 0.6B 4-step model ($83.14$) clearly outperforms CausVid~\cite{causvid} ($81.33$) and CMD~\cite{cmd} ($80.38$) and is comparable to Self Forcing~\cite{selfforcing} and Causal Forcing~\cite{causalforcing}.

Our contributions can be summarized as follows:
\begin{itemize}[leftmargin=1.5em]
    \item Through a camera-orbit study on interpolation and extrapolation tasks, we show that autoregressive modeling generalizes better than bidirectional modeling, demonstrating the advantage of autoregressive video modeling.

    \item We propose a native autoregressive (NAR) training recipe that combines Gradient-Decoupled Teacher Forcing pretraining and Causal Score Distillation to build native few-step autoregressive video diffusion models.

    \item We validate our approach and scale it up to 2B text-to-video generation models, outperforming representative bidirectional, autoregressive, and distillation baselines.
\end{itemize}

\section{Related Work}
\label{sec:related_work}

\paragraph{Autoregressive Visual Generation.}
Autoregressive (AR) visual generation represents visual signals as ordered sequences~\cite{pixelrnn,pixelcnn,meshxl,mar,var,equivariantimage}.
Along this direction, tokenized AR approaches discretize visual inputs into discrete tokens~\cite{vqvae,vqgan,magvit,magvitv2,omnitokenizer} for sequential or masked token prediction~\cite{parti,maskgit,var,infinity,hart,latentvideotransformer,videogpt,tats,cogvideo,phenaki,emu3,videopoet,ivideogpt,predictingvideovqvae,scalingarvideo}, whereas diffusion-based AR approaches~\cite{mar,nextstep1,nova,magi,diffusionforcing,geometryforcing} combine autoregressive conditioning with continuous diffusion~\cite{ddpm,flowmatching} to avoid quantization errors.
Video records the temporal evolution of the environment, which is a causal signal by nature.
Recent works build temporally autoregressive video generators along two main lines.
One line of work pretrains bidirectional video foundation models~\cite{dit,uvit,vdm,imagenvideo,makeavideo,videoldm,svd,animatediff,videocrafter1,walt,latte,opensora_plan,stepvideo,cogvideox,klingomni,wan,hunyuanvideo,lingbotvideo,moviegen,ltxvideo,ltx2,ltxreleases,minimaxh3} and adapts them into few-step autoregressive generators through multi-stage post-training~\cite{causvid,selfforcing,causalforcing,directforcing}.
Another line of work directly trains multi-step autoregressive video models that generate frames or frame chunks sequentially from scratch~\cite{pyramidflow,acdit,gpdit,skyreelsv2,magi1,ji2026videoar0}, but requires many denoising steps per chunk at inference.
Our work stands between these two lines: we directly pretrain a native autoregressive video model from scratch and distill it into a few-step generator without relying on bidirectional pretraining.

\paragraph{Diffusion Distillation for Real-time Generation.}
Although autoregressive models consider video causality, multi-step denoising per frame or chunk remains too slow for real-time generation. To reduce sampling steps, distribution matching distillation~\cite{diffinstruct,add,yin2311one,dmd2,sid} and trajectory-level consistency or flow-map models~\cite{consistency,lcm,ict,pcm,scm,shortcutmodels,meanflow} train a few-step generator from a multi-step diffusion teacher. In video generation, autoregressive distillation methods~\cite{causvid,selfforcing,causalforcing,diagonaldistillation} convert pretrained bidirectional video models into few-step causal generators. To reduce error accumulation during long rollouts, subsequent works train on self-generated or resampled history~\cite{selfforcingpp,resamplingforcing} and introduce KV-cache management or reward-guided training~\cite{longlive,rewardforcing}. In addition, SGF~\cite{sgf} and SGF+~\cite{sgfplus} identify gradient conflicts between context encoding and frame denoising during the distillation stage. Unlike these methods that only address gradient conflicts during post-training distillation, we resolve gradient conflicts at the more fundamental pretraining stage through Decoupled Muon and an independent KV-cache writer.

Despite their inference speed, existing few-step causal video generators still rely on a bidirectional pretrained base model and require multiple post-training stages to bridge the bidirectional-to-causal gap. Concurrent work DirectForcing~\cite{directforcing} shares the motivation of simplifying these training stages, yet it still depends on a pretrained bidirectional model and does not fundamentally resolve this issue. In contrast, we propose Causal Score Distillation (CSD) on top of our natively pretrained causal model. Without relying on bidirectional pretraining, CSD benefits from a stronger causal teacher and more accurate score estimation on aligned clean context, offering a simplified and scalable training recipe for few-step autoregressive video generation.

\paragraph{Streaming Video Generation Applications.}
Streaming autoregressive video generation serves as a core engine for visual planning, embodied control, and interactive world modeling across many real-time downstream applications. In robotics and vision-language-action (VLA) systems, generated future frames provide visual plans for action selection~\cite{unipi,robodreamer,gen2act,dreamitate}, while predictive visual representations and joint video--action world models support policy learning~\cite{gr1,vpp,pad,uwm,uva,cosmospolicy,lingbotva} and action-conditioned simulation~\cite{unisim,avid,vid2world}. Similarly, interactive games and multimodal world models~\cite{genie,diamond,gamengen,mineworld,solaris,multiworld,infiniteworlds,dreamxworld,echowm,matrixgame35,happyoyster} continuously update visual states from live user controls, camera motion, or language inputs, while streaming living avatars and digital humans~\cite{talkingmachines,lpm10,echoavatar,discoforcing} synthesize responsive character performances from online audio or motion streams. These broad downstream applications make native, low-latency autoregressive video generation a critical research problem.

\begin{figure}[!t]
    \centering
    \setlength{\abovecaptionskip}{4pt}
    \includegraphics[width=\linewidth]{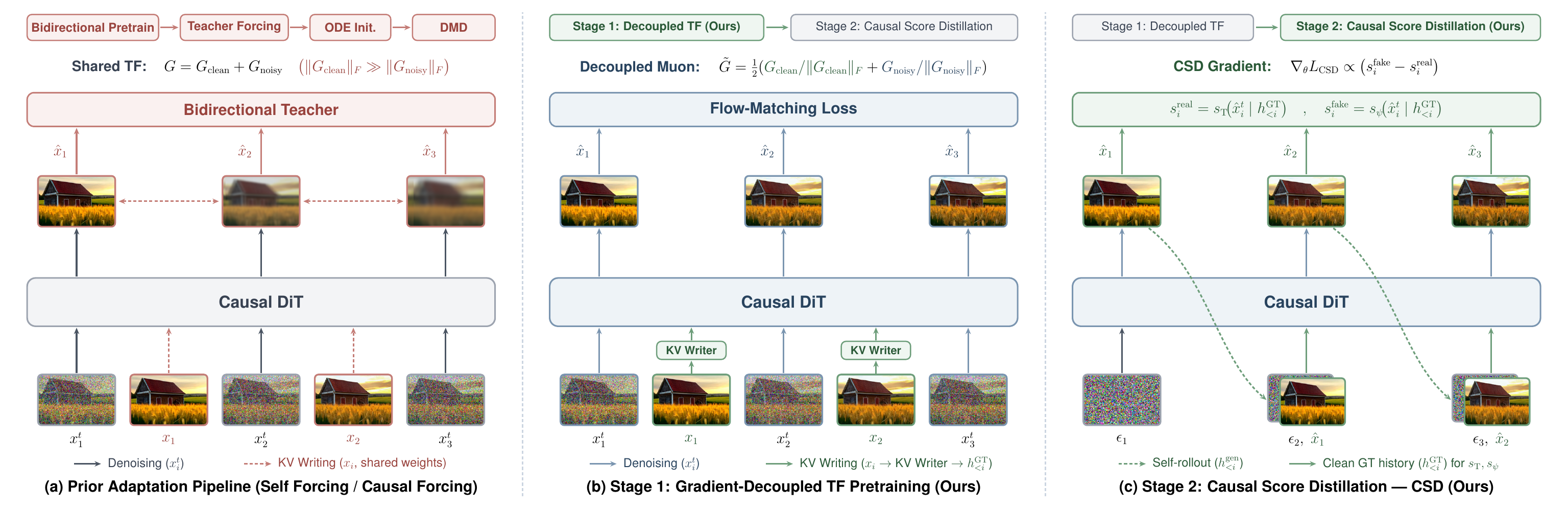}
    \caption{\textbf{Comparison of prior pipelines and our Native Autoregressive (NAR).}
    (a) Prior pipelines~\cite{selfforcing,causalforcing} adapt a bidirectional model through teacher forcing, ODE initialization, and DMD with a bidirectional teacher, where shared weights cause gradient conflict between clean KV writing and noisy denoising.
    (b) Stage 1 separates clean KV writing from noisy denoising with an independent KV writer and balances their gradient norms with Decoupled Muon.
    (c) Stage 2, Causal Score Distillation (CSD), distills the pretrained causal teacher directly into a few-step generator, where both the causal teacher $s_{\mathrm{T}}$ and fake-score model $s_\psi$ condition on clean GT history $h_{<i}^{\mathrm{GT}}$.}
    \label{fig:method_overview}
\end{figure}

\section{Preliminary Study}
\label{sec:ntf_motivation}

\paragraph{Bidirectional vs.\ Autoregressive Modeling.}
Videos evolve sequentially over time, where each frame transitions from past observations.
Given an initial condition $x_0$ and a sequence of $N$ temporal video units $x_{1:N}$ (frames or frame chunks), a bidirectional model learns the clip-level joint distribution $p(x_{1:N}\mid x_0)$ by allowing every unit to attend to both past and future frames.
In contrast, a temporal-level autoregressive (AR) model factorizes generation along time as $\prod_{i=1}^{N} p(x_i\mid x_{<i})$, where teacher forcing supplies clean ground-truth frames as the history $x_{<i}$.
This causal factorization changes training in two ways: \emph{task diversity} and \emph{task difficulty}.
First, instead of treating an entire video as a single clip-level mapping tied to $x_0$, teacher forcing decomposes one video into $N$ step-wise transition tasks across all sequence positions, where each unit $x_i$ serves both as a prediction target and as clean context for later frames.
Second, rather than inferring all distant frames jointly from $x_0$ alone, each AR step only predicts the immediate next unit under the strong constraint of clean preceding frames.
These denser and simpler local tasks encourage the model to learn reusable local transitions rather than memorizing whole-clip trajectories tied to specific starting frames.

\paragraph{Orbit Video Case Study.}
To verify this hypothesis in a controlled setting, we design a single-scene camera-orbit study (Fig.~\ref{fig:orbit}).
In a static 3D scene, we render 121 views at equal angular intervals along one full $360^\circ$ camera orbit, where starting from any view forms a valid full-orbit video over the same set of frames.
We train both a bidirectional model and a teacher-forcing AR model on full-orbit videos starting only from frames 0 and 60, which cover all 121 views but only two starting positions.
At inference, we test both models from an unseen starting view (frame 14) on two tasks: interpolation over one orbit, and extrapolation over four orbits beyond the training length (using a 17-frame sliding attention window for the AR model and joint generation for the bidirectional model).

As shown in Fig.~\ref{fig:orbit}(a) and (b), the bidirectional model fails to produce accurate views from the held-out starting frame and degrades over four orbits, indicating that clip-level joint training binds generation to the two seen starting positions and the fixed training length.
In contrast, the AR model closely follows the reference trajectory in both settings: because intermediate frame-to-frame transitions around frame 14 are already supervised during teacher forcing, the model can reuse these local transitions from an unseen start and apply them repeatedly within a sliding window over multiple orbits.
These observations highlight the structural benefits of autoregressive modeling, motivating us to explore native autoregressive video generation in the following section.

\section{Method}
\label{sec:method}
\label{sec:ntf_pretraining}
In this section, we present our Native Autoregressive (NAR) video generation framework (Fig.~\ref{fig:method_overview}). Building on the preliminary study in Sec.~\ref{sec:ntf_motivation}, we first introduce Gradient-Decoupled Teacher Forcing (Sec.~\ref{sec:tf_objective}), which resolves the gradient conflict in standard teacher forcing through Decoupled Muon (Sec.~\ref{sec:decoupled_muon}) and an independent KV-cache writer (Sec.~\ref{sec:sgf_plus}). Finally, we propose Causal Score Distillation (CSD) to distill the pretrained causal model into a few-step generator (Sec.~\ref{sec:ctd}).

\subsection{Gradient-Decoupled Teacher Forcing}
\label{sec:tf_objective}
Teacher forcing trains an autoregressive video model by breaking down video generation into sequential chunk prediction tasks conditioned on ground-truth history. Let $x_i$ denote latent video block $i$ and $N$ denote the number of blocks. The history $h_{<i}^{\mathrm{GT}}$ is encoded from preceding blocks $x_{<i}$ with text or class conditions omitted for brevity. Under the flow-matching objective~\cite{flowmatching}, we corrupt target blocks at noise level $t\in(0,1)$ as $x_i^t=(1-t)x_i+t\epsilon_i$ with noise $\epsilon_i$, and train the network $v_\theta$ to predict the velocity $\epsilon_i-x_i$:
\begin{equation}
    L_{\mathrm{TF}}
    =\mathbb{E}\!\left[
        \sum_{i=1}^{N}
        \left\|v_\theta(x_i^t,t\mid h_{<i}^{\mathrm{GT}})
        -(\epsilon_i-x_i)\right\|_2^2
    \right].
    \label{eq:ntf_objective}
\end{equation}

Unlike prior methods~\cite{magi1,cmd} that inject noise into context frames or sample independent per-frame noise levels~\cite{diffusionforcing}, we find that clean history with per-sample noise yields the strongest teacher forcing performance (Table~\ref{tab:context_noise_ablation}).

However, teacher forcing requires a single backbone $v_\theta$ to perform two different computations: encoding history into the KV cache and denoising target frames.
As noted in SGF+~\cite{sgfplus}, the two tasks cause a severe gradient conflict.
We resolve this gradient conflict in teacher forcing through Decoupled Muon and an independent KV-cache writer, yielding much stronger teacher forcing.

\noindent\textbf{Decoupled Muon.}
\label{sec:decoupled_muon}
Inspired by the fast convergence of the Muon optimizer in large language model pretraining~\cite{muon,muon_llm,kimik2}, we adopt Muon to accelerate teacher-forcing training.
However, teacher forcing involves two computations---encoding history into the KV cache and denoising target frames---whose gradients $G_{\mathrm{clean}}$ and $G_{\mathrm{noisy}}$ have very different scales ($\|G_{\mathrm{clean}}\|_F \gg \|G_{\mathrm{noisy}}\|_F$).
Directly summing them on shared weights lets the larger clean-history gradient dominate the update.
To resolve this scale conflict, Decoupled Muon normalizes the two gradients separately before combining them:
\begin{equation}
    \tilde{G} = \frac{1}{2}\!\left(
        \frac{G_{\mathrm{clean}}}{\|G_{\mathrm{clean}}\|_F}
        + \frac{G_{\mathrm{noisy}}}{\|G_{\mathrm{noisy}}\|_F}
    \right).
    \label{eq:decoupled_muon_grad}
\end{equation}
Feeding $\tilde{G}$ into Muon gives both computations equal scale.

\noindent\textbf{Independent KV-cache Writer.}
\label{sec:sgf_plus}
Although Decoupled Muon resolves the gradient scale mismatch between $G_{\mathrm{clean}}$ and $G_{\mathrm{noisy}}$, summing their unit vectors in Eq.~\eqref{eq:decoupled_muon_grad} still suffers from directional gradient cancellation on shared weights~\cite{sgfplus}.
To eliminate this directional conflict during teacher-forcing pretraining, we decouple the model into two parameter sets: a compact KV-cache writer $\mathcal C_{\theta_c}$ and a denoising reader $\mathcal D_{\theta_d}$.

Specifically, the writer encodes clean ground-truth history $x_{<i}$ and condition $y$ at noise level zero using block-causal attention:
\begin{equation}
    h_{<i}^{\mathrm{GT}}
    =\mathcal C_{\theta_c}(x_{<i},0\mid y),
    \label{eq:writer_history}
\end{equation}
passing the layer-wise K/V cache $h_{<i}^{\mathrm{GT}}$ to the reader without outputting a video prediction.
For each noisy block, the reader attends only to $h_{<i}^{\mathrm{GT}}$ from preceding blocks, and both parameter sets are trained jointly with the flow-matching loss:
\begin{equation}
    L_{\mathrm{TF}}
    =\mathbb E\!\left[
        \sum_{i=1}^{N}
        \left\|
            \mathcal D_{\theta_d}
            (x_i^t,t\mid h_{<i}^{\mathrm{GT}},y)
            -(\epsilon_i-x_i)
        \right\|_2^2
    \right].
    \label{eq:writer_reader_loss}
\end{equation}
Gradients from $L_{\mathrm{TF}}$ flow through $h_{<i}^{\mathrm{GT}}$ to update $\theta_c$ while updating $\theta_d$ directly, resolving the directional gradient conflict with a lightweight writer (Table~\ref{tab:sgf_results}).

\subsection{Causal Score Distillation}
\label{sec:ctd}
To compress our multi-step causal model into a few-step generator, we propose Causal Score Distillation (CSD), which distills the student using a causal real-score teacher $s_{\mathrm{T}}$ and a causal fake-score model $s_\psi$. Both score models and the student generator are initialized from our causal model pretrained with Decoupled Muon and the independent KV-cache writer.
During distillation, the student generator produces $\hat{x}_i$ conditioned on its own generated history $h_{<i}^{\mathrm{gen}}$.
For scoring, we corrupt only the current generated block as $\hat{x}_i^t=(1-t)\hat{x}_i+t\epsilon_i$ and evaluate both the frozen real-score teacher $s_{\mathrm{T}}$ and trainable fake-score model $s_\psi$ under the same clean GT history $h_{<i}^{\mathrm{GT}}$:
\begin{equation}
    s_i^{\mathrm{real}}=s_{\mathrm{T}}(\hat{x}_i^t,t\mid h_{<i}^{\mathrm{GT}}),
    \quad
    s_i^{\mathrm{fake}}=s_\psi(\hat{x}_i^t,t\mid h_{<i}^{\mathrm{GT}}).
    \label{eq:ctd_scores}
\end{equation}
Following distribution matching distillation~\citep{yin2311one}, we update the student generator with the score difference weighted by $w(t)(1-t)$:
\begin{equation}
    \frac{\partial L_{\mathrm{CSD}}}{\partial\theta}
    =\mathbb{E}\!\left[
        \sum_{i=1}^{N}w(t)(1-t)
        (s_i^{\mathrm{fake}}-s_i^{\mathrm{real}})^\top
        \frac{\partial\hat{x}_i}{\partial\theta}
    \right],
    \label{eq:ctd_gradient}
\end{equation}
while training $s_\psi$ on detached student samples $\hat{x}_i$ with the flow-matching loss:
\begin{equation}
    L_{\mathrm{fake}}=\mathbb{E}\!\left[\sum_{i=1}^{N}
        \left\|\frac{-\hat{x}_i^t-t\,s_i^{\mathrm{fake}}}{1-t}
        -(\epsilon_i-\hat{x}_i)\right\|_2^2\right],
    \label{eq:ctd_fake_loss}
\end{equation}
where $\frac{-\hat{x}_i^t-t\,s_i^{\mathrm{fake}}}{1-t}$ converts the fake score into velocity.

Compared with existing autoregressive distillation pipelines, CSD offers two key advantages:
(1) \emph{A stronger causal teacher without bidirectional adaptation gap.} Prior methods~\citep{causvid,selfforcing,causalforcing} rely on a bidirectional teacher that attends to future frames unavailable to the causal student, or adapt a bidirectional model into a causal teacher~\citep{cmd}, which suffers from two-stage adaptation degradation (Table~\ref{tab:i2v_results}). Removing the bidirectional stage yields a stronger native causal teacher that is structurally aligned with the student.
(2) \emph{Aligned clean context for score estimation.} While Context-Matched Distillation (CMD)~\citep{cmd} trains its teacher with independently noised histories and feeds student-generated or noise-corrupted prefixes during distillation, we condition both $s_{\mathrm{T}}$ and $s_\psi$ on clean ground-truth (GT) history $h_{<i}^{\mathrm{GT}}$ encoded by the independent KV-cache writer, matching our clean-context pretraining (Table~\ref{tab:context_noise_ablation}) and keeping rollout errors out of the conditioning context for better few-step generation quality (Table~\ref{tab:ctd_ablation}).

Together, these components form a complete native pipeline from teacher-forcing pretraining to few-step causal generation. The flow-matching objective defines the step-wise prediction target on clean context, Decoupled Muon and the independent KV-cache writer resolve the gradient conflict between clean-context encoding and noisy-block denoising, and Causal Score Distillation compresses sampling steps without relying on a bidirectional teacher.

\begin{table}[!t]
    \centering
    \captionsetup{skip=3pt}
    \caption{\textbf{Text-to-Video Evaluation on VBench.}
    Following the evaluation protocol of Causal Forcing~\citep{causalforcing}, we report VBench Total, Quality, and Semantic scores, along with Dynamic Degree (Dynamic.), VisionReward (Vision.), and Instruction Following (Instruct., $\times100$) evaluated on 100 prompts.
    Throughput (FPS) and latency (s) are measured on a single H200 GPU.
    Without bidirectional video pretraining, our \textbf{NAR-2B-Multistep} and \textbf{NAR-0.6B-Multistep} achieve the highest overall VBench scores, while \textbf{NAR-0.6B-4step} reaches 44.07 FPS with strong generation quality.}
    \label{tab:t2v_comparison}
    \footnotesize
    \renewcommand{\arraystretch}{0.88}
    \setlength{\tabcolsep}{2.5pt}
    \begin{tabular}{@{}l*{8}{c}@{}}
        \toprule
        Model & Throughput $\uparrow$ & Latency $\downarrow$ & Total $\uparrow$ & Quality $\uparrow$ & Semantic $\uparrow$ & Dynamic. $\uparrow$ & Vision. $\uparrow$ & Instruct. $\uparrow$ \\
        \midrule
        \multicolumn{9}{@{}l}{\textit{Bidirectional Diffusion Models}} \\
        \quad LTX-1.9B~\cite{ltxvideo} & 11.28 & 10.72 & 79.83 & 81.88 & 71.62 & 46.00 & $-6.22$ & $-38.00$ \\
        \quad Wan2.1-1.3B~\cite{wan} & 0.90 & 90.00 & 83.37 & 84.30 & 79.65 & 61.00 & 5.28 & 42.00 \\
        \midrule
        \multicolumn{9}{@{}l}{\textit{Autoregressive Diffusion Models}} \\
        \quad NOVA~\cite{nova} & 1.53 & 21.55 & 80.31 & 80.66 & 78.92 & 46.00 & $-7.38$ & $-16.00$ \\
        \quad Pyramid Flow~\cite{pyramidflow} & 4.71 & 25.66 & 80.75 & 83.41 & 70.11 & 16.00 & 4.06 & $-2.00$ \\
        \quad SkyReels-V2-1.3B~\cite{skyreelsv2} & 0.94 & 104.00 & 81.97 & 83.96 & 74.01 & 37.00 & 3.58 & 32.00 \\
        \quad MAGI-1-4.5B~\cite{magi1} & 0.19 & 302.00 & 78.88 & 81.67 & 67.72 & 42.00 & 0.77 & 8.00 \\
        \midrule
        \multicolumn{9}{@{}l}{\textit{Distilled Video Models}} \\
        \quad CausVid~\cite{causvid} & 22.50 & 0.31 & 81.33 & 83.98 & 70.72 & 62.00 & 5.74 & 12.00 \\
        \quad Self Forcing~\cite{selfforcing} & 22.50 & 0.31 & 83.74 & 84.48 & 80.77 & 57.00 & 5.82 & 48.00 \\
        \quad Causal Forcing~\cite{causalforcing} & 22.50 & 0.31 & 84.04 & 84.59 & \textbf{81.84} & 68.00 & 6.33 & 56.00 \\
        \quad CMD~\cite{cmd} & \textbf{44.07} & \textbf{0.04} & 80.38 & 82.11 & 73.47 & 61.00 & 1.98 & 6.00 \\
        \midrule
        \multicolumn{9}{@{}l}{\textit{Ours}} \\
        \rowcolor{oursrow}\quad \textbf{NAR-2B-Multistep} & 1.33 & 2.71 & \textbf{84.70} & \textbf{85.47} & 81.61 & 86.00 & \textbf{10.20} & \textbf{92.00} \\
        \rowcolor{oursrow}\quad \textbf{NAR-0.6B-Multistep} & 1.40 & 2.80 & 84.33 & 85.25 & 80.65 & \textbf{88.00} & 5.51 & 72.00 \\
        \rowcolor{oursrow}\quad \textbf{NAR-0.6B-4step} & \textbf{44.07} & \textbf{0.04} & 83.14 & 85.17 & 75.01 & 73.00 & 8.09 & 66.00 \\
        \bottomrule
    \end{tabular}
\end{table}

\begingroup
\setlength{\floatsep}{8pt plus 2pt minus 2pt}
\setlength{\textfloatsep}{10pt plus 2pt minus 2pt}
\setlength{\intextsep}{8pt plus 2pt minus 2pt}
\section{Experiments}
We first present our main text-to-video results (Sec.~\ref{sec:exp_main}), followed by controlled image-to-video ablation studies on UCF-101 (Sec.~\ref{sec:exp_ablation}) and qualitative comparisons (Sec.~\ref{sec:exp_qualitative}).

\subsection{Main Results}
\label{sec:exp_main}
We scale our NAR training recipe to large-scale text-to-video generation and compare it against representative video generation models.

\noindent\textbf{Implementation Details.}
We initialize our backbones from Cosmos-Predict T2I $0.6$B and $2$B~\cite{cosmos} with the Wan2.1 VAE~\cite{wan}, pretrain both $0.6$B and $2$B multi-step models on $64$ H200 GPUs with a batch size of $256$, and distill the $0.6$B model into a few-step generator. We evaluate all models on VBench~\cite{vbench}. For training data, we curate $1.25$M filtered $5\text{ s}$ video clips ($12\text{ FPS}$, $384\times 640$) and caption them with Qwen3.8-27B using the MiniMax-H3~\cite{minimaxh3} template.

\noindent\textbf{Quantitative Results.}
Figure~\ref{fig:video-scale-vbench}(c) and Table~\ref{tab:t2v_comparison} compare our models against representative baselines on VBench. Among multi-step models, \textbf{NAR-0.6B-Multistep} and \textbf{NAR-2B-Multistep} achieve the highest scores on most metrics, outperforming larger bidirectional diffusion models (LTX-1.9B~\cite{ltxvideo}, Wan2.1-1.3B~\cite{wan}) and multi-step autoregressive models (NOVA~\cite{nova}, Pyramid Flow~\cite{pyramidflow}, SkyReels-V2-1.3B~\cite{skyreelsv2}, MAGI-1-4.5B~\cite{magi1}) despite using much fewer training videos. Moreover, scaling from $0.6$B to $2$B consistently improves VBench Total, Quality, and Semantic scores as well as VisionReward and Instruction Following, validating the model scalability of our pretraining recipe in text-to-video generation. Among few-step distilled models, \textbf{NAR-0.6B-4step} clearly outperforms CausVid~\cite{causvid} and CMD~\cite{cmd} and achieves overall quality comparable to Self Forcing~\cite{selfforcing} and Causal Forcing~\cite{causalforcing} at higher inference throughput and lower latency. Because our few-step model uses only a $0.6$B backbone and a smaller video dataset, scaling up model size and training data offers clear potential to surpass Self Forcing and Causal Forcing.

\noindent\textbf{Discussion.}
Initializing from a pretrained text-to-image (T2I) model does not weaken our claim of training an autoregressive video model from scratch for two reasons. First, teacher forcing theoretically includes single-image generation when generating the first frame without context, so all temporal transitions are still learned from scratch. Second, standard bidirectional video models~\cite{wan,cosmos} also initialize from pretrained T2I weights when training video generation from scratch.

\subsection{Ablation Study}
\label{sec:exp_ablation}
First, we establish a solid teacher-forcing baseline. Then, we examine optimizer choices, KV-cache writer design, and model scaling behavior. Finally, we evaluate Causal Score Distillation for few-step generation.

\noindent\textbf{Setup and Metrics.}
We train a $300$M Wan-DiT~\cite{wan} on UCF-101 clips ($17\times 256\times 256$) with batch size $1{,}024$.
Given the first frame and class label, the model generates the $16$ frames on 10k clips.  We evaluate FVD~\cite{fvd}, PSNR, CLIP similarity~(CLIP)~\cite{clip}, and Imaging Quality~(IQ)~\cite{musiq}.

\noindent\textbf{Training Allocation Between Teacher Forcing and Bidirectional Training.}
We first study how to allocate training steps between bidirectional (Bidi) training and teacher-forcing (TF) training in Table~\ref{tab:i2v_results}.
Under the same 200k-step budget, pure teacher-forcing training from scratch outperforms both pure bidirectional training and two-stage Bidi-to-TF adaptation across all metrics. More importantly, allocating more steps to bidirectional pretraining before teacher-forcing adaptation degrades final autoregressive generation quality, showing that native autoregressive pretraining is more effective than two-stage adaptation.

\noindent\textbf{Noise Scheduling.}
Noise scheduling is important in NAR training. We evaluate the noise strategies for context frames and target denoising frames using the naive Muon optimizer in Table~\ref{tab:context_noise_ablation}.
Prior autoregressive works~\cite{magi1,cmd} suggest adding noise to context frames during training, while Diffusion Forcing~\cite{diffusionforcing} uses independent per-frame noise. In Table~\ref{tab:context_noise_ablation}, we find that per-sample and per-frame noise have little impact on the results, whereas per-sample noisy context has a clear negative effect. We therefore use clean context with per-sample noise by default.

\begin{table}[!htbp]
\centering
\setlength{\tabcolsep}{0pt}
\renewcommand{\arraystretch}{0}
\begin{tabular}{@{}p{0.485\linewidth}@{\hspace{0.03\linewidth}}p{0.485\linewidth}@{}}

\begin{minipage}[t]{\linewidth}
\setlength{\parskip}{0pt}
    \captionsetup{font=small,skip=3pt}
    \captionof{table}{\textbf{Ablation on computation allocation.} We compare pure bidirectional (Bidi), two-stage Bidi-to-TF, and pure teacher-forcing (TF) training across step budgets. Pure 200k-step TF outperforms 200k-step Bidi and all two-stage schedules on all metrics.}
    \label{tab:i2v_results}
\end{minipage} &

\begin{minipage}[t]{\linewidth}
\setlength{\parskip}{0pt}
    \captionsetup{font=small,skip=3pt}
    \captionof{table}{\textbf{Ablation on KV-cache writer design.} We compare a shared backbone (w/o) against independent KV-cache writers of different capacities (300M, 151M, and 75M) and per-frame KV sizes (\textit{Full} vs.\ \textit{Half}). Smaller writers perform progressively better, and halving the KV size barely affects quality.}
    \label{tab:sgf_results}
\end{minipage} \\
\begin{minipage}[t]{\linewidth}
\vspace{0pt}
\setlength{\parskip}{0pt}
\centering
\fontsize{9}{10.5}\selectfont
    \renewcommand{\arraystretch}{0.88}
    \setlength{\tabcolsep}{1.5pt}
    \begin{tabular*}{\linewidth}{@{\extracolsep{\fill}}llcccc@{}}
        \toprule
        Bidi & TF (step) & FVD $\downarrow$ & PSNR $\uparrow$ & CLIP $\uparrow$ & \shortstack{IQ (\%)\\$\uparrow$} \\
        \midrule
        \raisebox{-0.14\height}{\includegraphics[height=1.60ex]{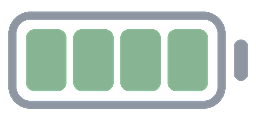}}~200k & \raisebox{-0.14\height}{\includegraphics[height=1.60ex]{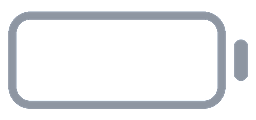}}~-       & 195 & 17.48 & 82.16 & 39.30 \\
        \raisebox{-0.14\height}{\includegraphics[height=1.60ex]{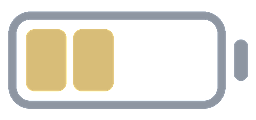}}~100k & \raisebox{-0.14\height}{\includegraphics[height=1.60ex]{arxiv/figures/battery/batt_100k.png}}~100k & 197 & 17.76 & 82.51 & 39.70 \\
        \raisebox{-0.14\height}{\includegraphics[height=1.60ex]{arxiv/figures/battery/batt_100k.png}}~100k & \raisebox{-0.14\height}{\includegraphics[height=1.60ex]{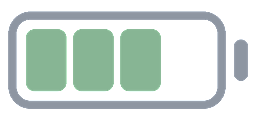}}~150k & 200 & 17.73 & 82.40 & 39.62 \\
        \raisebox{-0.14\height}{\includegraphics[height=1.60ex]{arxiv/figures/battery/batt_100k.png}}~100k & \raisebox{-0.14\height}{\includegraphics[height=1.60ex]{arxiv/figures/battery/batt_200k.png}}~200k & 201 & 17.46 & 81.71 & 39.70 \\
        \raisebox{-0.14\height}{\includegraphics[height=1.60ex]{arxiv/figures/battery/batt_150k.png}}~150k & \raisebox{-0.14\height}{\includegraphics[height=1.60ex]{arxiv/figures/battery/batt_100k.png}}~100k & 198 & 17.75 & 82.61 & 39.70 \\
        \raisebox{-0.14\height}{\includegraphics[height=1.60ex]{arxiv/figures/battery/batt_200k.png}}~200k & \raisebox{-0.14\height}{\includegraphics[height=1.60ex]{arxiv/figures/battery/batt_100k.png}}~100k & 202 & 17.67 & 82.53 & 39.60 \\
        \raisebox{-0.14\height}{\includegraphics[height=1.60ex]{arxiv/figures/battery/batt_0.png}}~-       & \raisebox{-0.14\height}{\includegraphics[height=1.60ex]{arxiv/figures/battery/batt_200k.png}}~200k & \textbf{190} & \textbf{17.86} & \textbf{83.03} & \textbf{40.00} \\
        \bottomrule
    \end{tabular*}
\end{minipage} &
\begin{minipage}[t]{\linewidth}
\vspace{0pt}
\setlength{\parskip}{0pt}
\centering
\fontsize{9}{10.5}\selectfont
    \renewcommand{\arraystretch}{0.89}
    \setlength{\tabcolsep}{1.5pt}
    \begin{tabular*}{\linewidth}{@{\extracolsep{\fill}}cccccc@{}}
        \toprule
        KV-writer & KV-size & FVD $\downarrow$ & PSNR $\uparrow$ & CLIP $\uparrow$ & \shortstack{IQ (\%)\\$\uparrow$} \\
        \midrule
        w/o & Full & 184 & 17.81 & 83.23 & 39.90 \\
        300M & Full & 205 & 17.82 & 83.60 & 40.10 \\
        300M & Half & 204 & 17.78 & 83.13 & 39.90 \\
        151M & Full & 189 & 17.98 & 83.91 & \textbf{40.20} \\
        75M & Full  & \textbf{153} & \textbf{18.22} & \textbf{83.96} & 40.10 \\
        \bottomrule
    \end{tabular*}
\end{minipage}
\end{tabular}

\end{table}

\noindent\textbf{Optimizer Design.}
We compare optimizer choices for teacher-forcing pretraining in Table~\ref{tab:optimizer_results}.
Compared with the standard AdamW baseline, switching to naive Muon reduces FVD and improves CLIP similarity.
By normalizing clean-context and noisy-target gradients separately, Decoupled Muon achieves further gains in FVD and image quality while keeping PSNR and CLIP comparable, delivering better overall performance.

\noindent\textbf{KV-cache Writer Design.}
We study the capacity and KV-cache size of the independent KV-cache writer in Table~\ref{tab:sgf_results}.
First, reducing the KV-cache writer size from 300M to 151M and 75M steadily improves overall performance, with the 75M writer achieving the best FVD, PSNR, and CLIP scores.
This indicates that because encoding clean context frames into the KV cache is easier than denoising noisy frames, an overly large writer is prone to overfitting.
Second, with the independent writer, halving the per-frame KV-cache size during writing (\textit{Half} vs.\ \textit{Full} on the 300M writer) has little impact on performance.
This suggests that the independent writer enables flexible KV-cache management during pretraining, which we leave for future work.

\begin{table}[!htbp]
\centering
\setlength{\tabcolsep}{0pt}
\renewcommand{\arraystretch}{0}
\begin{tabular}{@{}p{0.485\linewidth}@{\hspace{0.03\linewidth}}p{0.485\linewidth}@{}}

\begin{minipage}[t]{\linewidth}
\setlength{\parskip}{0pt}
    \captionsetup{font=small,skip=3pt}
    \captionof{table}{\textbf{Ablation on Teacher Forcing noise schedule.} We compare per-sample and per-frame target noise under clean or noisy context using the naive Muon optimizer. Target noise granularity has little impact on performance, whereas per-sample noisy context degrades generation quality.}
    \label{tab:context_noise_ablation}
\end{minipage} &

\begin{minipage}[t]{\linewidth}
\setlength{\parskip}{0pt}
    \captionsetup{font=small,skip=3pt}
    \captionof{table}{\textbf{Ablation on optimizer choice.} We compare AdamW, naive Muon, and Decoupled Muon for teacher-forcing pretraining. Decoupled Muon achieves the best FVD and image quality while remaining comparable on PSNR and CLIP.}
    \label{tab:optimizer_results}
\end{minipage} \\
\begin{minipage}[t]{\linewidth}
\vspace{0pt}
\setlength{\parskip}{0pt}
\centering
\fontsize{9}{10.5}\selectfont
    \renewcommand{\arraystretch}{0.89}
    \setlength{\tabcolsep}{1.5pt}
    \begin{tabular*}{\linewidth}{@{\extracolsep{\fill}}cccccc@{}}
        \toprule
        \shortstack{Per-frame\\noise} & Context & FVD $\downarrow$ & PSNR $\uparrow$ & CLIP $\uparrow$ & \shortstack{IQ (\%)\\$\uparrow$} \\
        \midrule
        Per-sample & Noisy & 209 & 17.48 & 80.48 & 39.25 \\
        Per-frame  & Clean & 188 & 17.48 & 81.71 & 39.30 \\
        Per-sample & Clean & \textbf{184} & \textbf{17.81} & \textbf{83.23} & \textbf{39.90} \\
        \bottomrule
    \end{tabular*}
\end{minipage} &
\begin{minipage}[t]{\linewidth}
\vspace{0pt}
\setlength{\parskip}{0pt}
\centering
\fontsize{9}{10.5}\selectfont
    \renewcommand{\arraystretch}{0.89}
    \setlength{\tabcolsep}{1.5pt}
    \begin{tabular*}{\linewidth}{@{\extracolsep{\fill}}lrrrr@{}}
        \toprule
        Optimizer & FVD $\downarrow$ & PSNR $\uparrow$ & CLIP $\uparrow$ & \shortstack{IQ (\%)\\$\uparrow$} \\
        \midrule
        AdamW & 190 & \textbf{17.86} & 83.03 & 40.00 \\
        Muon & 184 & 17.81 & \textbf{83.23} & 39.90 \\
        Decoupled Muon & \textbf{177} & 17.75 & 82.99 & \textbf{40.30} \\
        \bottomrule
    \end{tabular*}
\end{minipage}
\end{tabular}

\end{table}

\noindent\textbf{Model Size Scalability.}
We next examine whether native autoregressive pretraining scales to larger backbones on UCF-101.
We compare 300M, 1.3B, and 5B Wan-DiT~\citep{wan} backbones in Fig.~\ref{fig:modelscaleup-ucf101}; due to computational resource limits, we train the 5B model for 15k steps and extrapolate the subsequent curve.
Even within the observed training steps, the 5B model already converges faster and reaches a lower training loss than smaller models, confirming that model scalability holds for native autoregressive pretraining. This shows the potential for training larger models.

\noindent\textbf{Causal Score Distillation.}
Finally, we examine whether our pretrained causal model can serve directly as the teacher to train a few-step generator without a bidirectional teacher (Table~\ref{tab:ctd_ablation}).
While reducing inference steps from 50 to 8 without classifier-free guidance, our Causal Score Distillation (CSD) outperforms both Self Forcing~\cite{selfforcing} and CMD~\cite{cmd} across all metrics and preserves semantic alignment and image quality comparable to the 50-NFE teacher.
Qualitative comparisons in Fig.~\ref{fig:ctd_boxing} further show that distilling from our causal teacher under clean GT context avoids the blurring in baselines and produces sharper, more consistent frames.

\begin{table}[!htbp]
    \centering
    \captionsetup{skip=2pt}
    \caption{\textbf{Ablation on autoregressive distillation methods.} Using our 50-NFE model with the 75M KV-cache writer as the base teacher, we compare 8-NFE Causal Score Distillation (CSD) against Self Forcing~\cite{selfforcing} and CMD~\cite{cmd}. CSD outperforms both baselines across all metrics.}
    \label{tab:ctd_ablation}
    \small
    \renewcommand{\arraystretch}{0.89}
    \setlength{\tabcolsep}{3pt}
    \begin{tabular*}{\linewidth}{@{\extracolsep{\fill}}lrrrrr@{}}
        \toprule
        Method & CFG & NFE & FVD $\downarrow$ & CLIP $\uparrow$ & IQ (\%) $\uparrow$ \\
        \midrule
        Base Model & 3 & 50 & 153 & 83.96 & 40.10 \\
        Self Forcing~\cite{selfforcing} & 1 & 8 & 262 & 78.90 & 38.97 \\
        CMD~\cite{cmd} & 1 & 8 & 210 & 83.18 & 40.52 \\
        Ours & 1 & 8 & \textbf{185} & \textbf{83.89} & \textbf{41.69} \\
        \bottomrule
    \end{tabular*}
\end{table}

\begin{figure}[!htbp]
\centering
\begin{minipage}[t]{0.485\linewidth}
\vspace{0pt}
\setlength{\parskip}{0pt}
\centering
    \captionsetup{font=small,skip=3pt}
    \includegraphics[width=\linewidth]{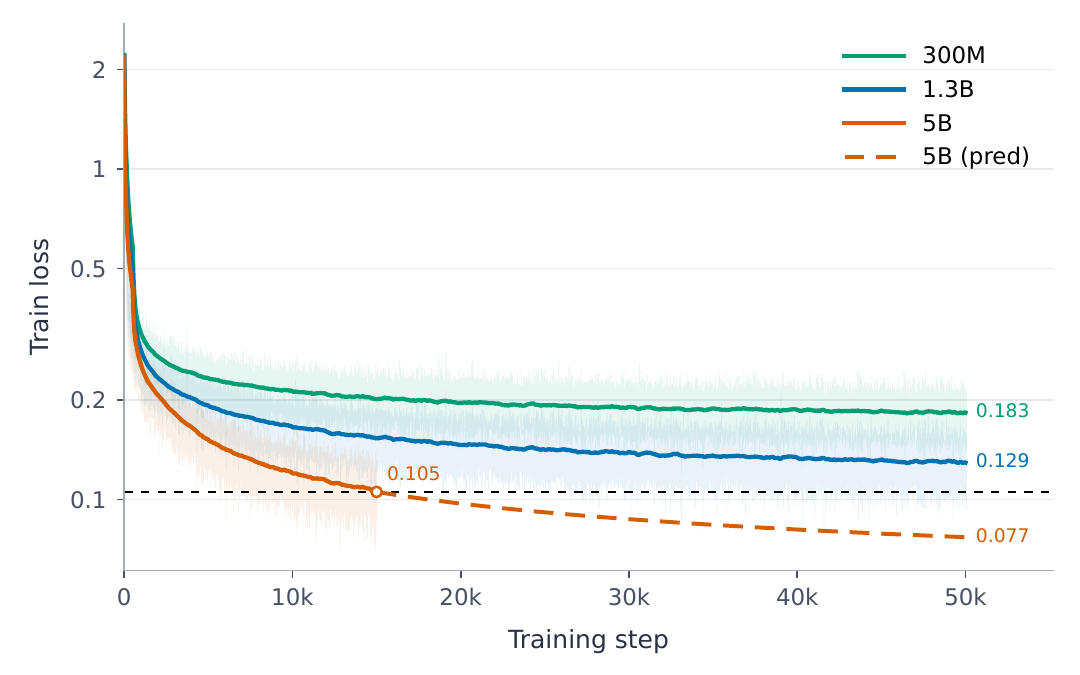}
    \captionof{figure}{\textbf{Ablation on model size scalability.} We compare training loss curves of 300M, 1.3B, and 5B Wan-DiT backbones on UCF-101 (with the dashed 5B curve after 15k steps extrapolated due to compute limits). Larger models converge faster and reach lower loss within the observed steps.}
    \label{fig:modelscaleup-ucf101}
\end{minipage}\hfill
\begin{minipage}[t]{0.485\linewidth}
\vspace{0pt}
\setlength{\parskip}{0pt}
\centering
    \captionsetup{font=small,skip=3pt}
    \includegraphics[width=\linewidth]{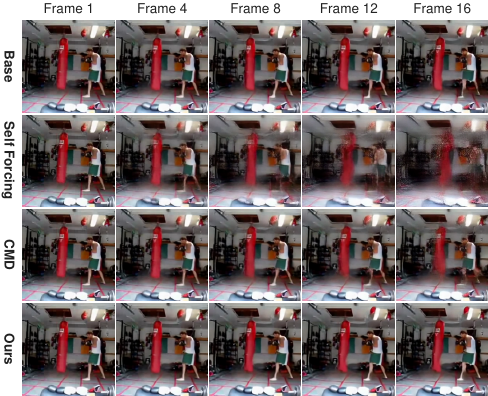}
    \captionof{figure}{\textbf{Visual comparison of distillation results on UCF-101.} Our Causal Score Distillation (CSD) produces clearer and more consistent frames across time than Self Forcing~\cite{selfforcing} and CMD~\cite{cmd}.}
    \label{fig:ctd_boxing}
\end{minipage}
\end{figure}

\subsection{Qualitative Results}
\label{sec:exp_qualitative}
Figure~\ref{fig:cosmos2b_qualitative_placeholder} presents qualitative results of our $0.6$B few-step model distilled from the $2$B causal model. First, as shown in Fig.~\ref{fig:cosmos2b_qualitative_placeholder}(a), NAR naturally supports both image-to-video (I2V) and text-to-video (T2V) generation through autoregressive pretraining. Our distilled model produces natural facial expressions and hand gestures while preserving speaker identity across chunks; in contrast, bidirectional T2V models cannot directly perform I2V without architectural or training modifications. Second, as shown in Fig.~\ref{fig:cosmos2b_qualitative_placeholder}(b), compared with MAGI-1 and Causal Forcing, our model maintains more consistent scene geometry, plausible water motion, and natural lighting across chunks with less color drift. Overall, these results show that our NAR model handles both I2V and T2V with superior visual quality.

\setlength{\intextsep}{5pt} \begin{figure}[H]
    \centering
    \captionsetup{font=small,aboveskip=3pt,belowskip=0pt}\includegraphics[width=\linewidth]{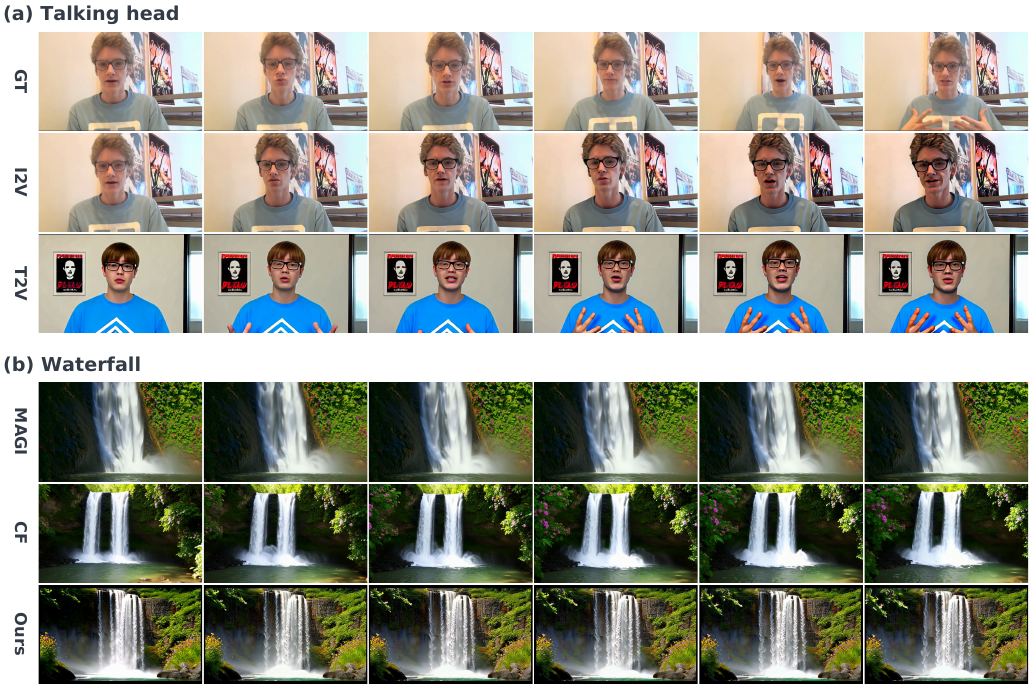}
    \caption{\textbf{Consistent appearance in selected videos.}
    (a) Talking-head generation by our distilled model on a training example.
    GT is a VAE reconstruction; I2V uses an input image, and T2V uses text only.
    (b) MAGI, Causal Forcing (CF), and our model use the same expanded VBench waterfall prompt.
    Native settings differ. In both panels, columns show relative video progress.}
    \label{fig:cosmos2b_qualitative_placeholder}
\end{figure}

\FloatBarrier
\endgroup

\section{Conclusion}
In this paper, we study native autoregressive (NAR) video generation without relying on bidirectional video pretraining. We propose Gradient-Decoupled Teacher Forcing, which combines Decoupled Muon and an independent KV-cache writer to resolve gradient conflicts during causal pretraining, and Causal Score Distillation (CSD) to distill our pretrained causal teacher into a fast few-step generator, greatly simplifying the training recipe for few-step autoregressive models. Experiments on UCF-101 and VBench text-to-video generation show that our native pipeline scales effectively up to 2B parameters and achieves strong generation quality and inference efficiency.

\noindent\textbf{Limitations and Future Work.}
Due to resource limits, our text-to-video models are initialized from pretrained text-to-image weights, and obtaining a few-step generator still requires a separate distillation stage after multi-step pretraining. In future work, we plan to explore image-video joint autoregressive pretraining from scratch as well as single-stage few-step autoregressive pretraining.

\newpage

\FloatBarrier
\bibliographystyle{plainnat}
\bibliography{arxiv/main}
\end{document}